\documentclass[11pt,a4paper]{article}

\usepackage[margin=1.0in]{geometry}
\usepackage[T1]{fontenc}
\usepackage{times}
\usepackage{amsmath,amssymb}
\usepackage{array}
\usepackage{booktabs}
\usepackage{tabularx}
\usepackage{makecell}
\usepackage{multirow}
\usepackage{graphicx}
\usepackage{xcolor}
\usepackage{tikz}
\usepackage{caption}
\usepackage{subcaption}
\usepackage{float}
\usepackage[round,authoryear]{natbib}
\usepackage[colorlinks=true,linkcolor=blue!60!black,citecolor=blue!60!black,urlcolor=blue!60!black]{hyperref}

\floatstyle{ruled}
\newfloat{algorithm}{t}{loa}
\floatname{algorithm}{Algorithm}
\newcommand{\algnum}[1]{\textcolor{black!55}{\scriptsize #1}}
\newcommand{\algkw}[1]{\textbf{#1}}
\newcommand{\algcmt}[1]{\hfill\textcolor{black!55}{$\triangleright$\,\textit{#1}}}

\newcommand{\cfahd}{\textsc{CF-AHD}}

\title{\textbf{Beyond Scalar Fitness: Counterfactual Feedback for\\LLM-Driven Automated Heuristic Design}}
\author{
  \textbf{Tianao Kang} \qquad \textbf{Yang Tang}$^{*}$ \\[4pt]
  East China University of Science and Technology \\[2pt]
  {\small $^{*}$Corresponding author: \texttt{yangtang@ecust.edu.cn}}
}
\date{}

\begin{document}
\maketitle

\begin{abstract}
Large language model-driven automated heuristic design (LLM-AHD) discovers executable heuristics for combinatorial optimization directly in program space. However, prevailing LLM-AHD frameworks provide only instance-level scalar fitness to the language model, obscuring which local decisions actually cause optimality gaps. Recent approaches that query pre-trained deep reinforcement learning (DRL) teachers refine the feedback granularity, but incur substantial problem-specific training and online inference overhead. Targeting the practical setting of few-shot, low-cost offline demonstrations, we propose \textbf{\cfahd{}}, a counterfactual-feedback evolutionary framework. Before code generation, \cfahd{} leverages a handful of small-scale offline reference solutions and applies lightweight counterfactual interventions that locally override candidate decisions while holding the rest of the candidate heuristic fixed. By directly measuring the resulting improvement in the true objective, \cfahd{} filters and ranks high-gain divergences to guide the LLM in formulating scale-invariant hypotheses, which are then evolved under complementary evolution with validation-based early stopping. Across Job Shop Scheduling (JSSP), Capacitated Vehicle Routing (including real-world CVRPLib X), and 1D Online Bin Packing (3D-OOD), \cfahd{} consistently outperforms fixed-budget EoH, ReEvo, and standard LACE in fewer rounds while achieving over $2.5\times$ higher sample efficiency.
\end{abstract}

\section{Introduction}

Combinatorial optimization problems underpin manufacturing scheduling, logistics routing, and resource allocation. Because most such problems are NP-hard, exact solvers often struggle under large scales or strict real-time constraints, leaving practical deployment heavily reliant on hand-crafted heuristics. Designing rules that remain both accurate and robust across scales typically demands months of domain expertise. Automated heuristic design (AHD)---historically pursued through hyper-heuristics~\citep{burke2013hyper} and genetic programming~\citep{langdon2013foundations}---seeks to automate this process, yet remains bounded by manually pre-specified operators and grammars. Large language models (LLMs) have opened this design space: frameworks such as FunSearch~\citep{romera2024funsearch}, EoH~\citep{liu2024eoh}, ReEvo~\citep{ye2024reevo}, MCTS-AHD~\citep{zheng2025mcts}, and LACE~\citep{gong2026lace} embed LLMs within iterative search loops to evolve executable code directly, surpassing classical human rules on a range of benchmarks.

Despite rapid advances in search organization, existing LLM-AHD methods remain bottlenecked by the coarse granularity of evaluation feedback. Standard loops return only instance-level scalar fitness---such as total makespan, total routing distance, or total bin count---to the LLM. Because solving a single instance entails hundreds to tens of thousands of coupled local choices, collapsing an entire decision trajectory into one scalar obscures which state-action decisions drive suboptimality, rendering subsequent code mutations largely trial-and-error. ReEvo introduces textual reflection comparing stronger and weaker parents, yet its reflections still rely solely on aggregate scores and static code without empirical verification of local causal effects. An alternative line of work queries pre-trained deep reinforcement learning (DRL) policies as behavioral teachers during evolution~\citep{chen2026teacher}; while informative, training specialized neural teachers for each new problem and performing repeated online neural queries imposes a high computational and engineering barrier.

Operations research practice offers an underexploited middle ground: although exact solvers or high-precision metaheuristics cannot readily tackle large-scale or online instances, they can solve a handful of small-scale instances offline at negligible one-time cost to obtain high-quality reference solutions. Focusing on \emph{few-shot, low-cost offline demonstration-guided AHD}, we introduce \textbf{\cfahd{}}.

Turning a few reference solutions into effective evolutionary guidance is non-trivial: naively exposing raw reference solutions or all raw disagreements to an LLM injects substantial instance-specific noise, since many local deviations from a global offline optimum actually degrade the candidate heuristic when applied in isolation. Prior to code generation, \cfahd{} performs lightweight \emph{counterfactual interventions}: holding the rest of the candidate heuristic unchanged, it overrides a local decision with the reference choice and measures the exact change in the true objective. Only verified positive-gain divergences ($\Delta > 0$) are retained and ranked by impact, then passed to the LLM alongside compact scale-invariant state contrasts. Guided by this causal evidence, the LLM induces transferable hypotheses and evolves executable programs within LACE's complementary evolutionary loop, where candidate retention is always governed strictly by the true physical objective.

Realizing this paradigm across heterogeneous combinatorial optimization domains poses two practical challenges. First, decision structures vary widely across tasks---spanning sequential constructive routing, online streaming bin packing with discrete integer plateaus, and hybrid constructive-plus-local-search scheduling with local-optimum barriers---requiring a unified intervention principle that handles both single-step replacement and zero-gain degeneracy. Second, prevailing LLM-AHD methods evolve for a fixed number of rounds and return the training-set winner, which is prone to late-stage overfitting on training instances or small scales.

Our main contributions are threefold:
\begin{enumerate}
    \item \textbf{The \cfahd{} counterfactual-feedback framework.} Under few-shot low-cost offline demonstrations, \cfahd{} introduces lightweight pre-generation counterfactual interventions to upgrade sparse scalar fitness into causally verified decision-level diagnostics, guiding LLMs to discover cross-scale heuristics within LACE complementary evolution.
    \item \textbf{Unified counterfactual instantiation across heterogeneous structures and validation early stopping.} Under a unified principle---single-step local intervention by default, generalized minimally upon zero-gain degeneracy---we instantiate \cfahd{} across sequential construction, discrete online packing, and hybrid local search; combined with unlabeled large-scale training probes and validation-based early stopping, this curtails overfitting while saving 10\%--17\% of search rounds.
    \item \textbf{Comprehensive empirical and mechanistic validation.} Across JSSP, CVRP (including official real-world CVRPLib X), and 3D out-of-distribution 1D OBP, \cfahd{} consistently outperforms fixed-budget EoH, ReEvo, and standard LACE in fewer rounds with $>2.5\times$ higher sample efficiency; targeted ablations and parent-to-child divergence tracking clarify the independent contribution of each component.
\end{enumerate}

\section{Related Work}

\subsection{Traditional AHD and Neural Combinatorial Optimization}

Early AHD research developed primarily along hyper-heuristics~\citep{burke2013hyper} and genetic programming~\citep{langdon2013foundations}. While hyper-heuristics select or recombine pre-defined heuristic components to achieve cross-instance generalization, their expressive ceiling is bounded by human-engineered building blocks.

With deep learning, neural combinatorial optimization (NCO) has pursued end-to-end instance-level policies. Foundational approaches such as POMO~\citep{kwon2020pomo} exploit problem symmetries for multi-start rollout sampling to cut reinforcement learning variance, while LEHD~\citep{luo2023lehd} adopts a light-encoder heavy-decoder design to improve generalization toward thousand-node routing instances. Recent NCO advances have progressed along three main fronts: (i) multi-task and generalist foundation architectures, including MVMoE~\citep{zhou2024mvmoe}, which routes diverse VRP variants via mixture-of-experts, and GOAL~\citep{drakulic2025goal}, which applies a shared mixed-attention backbone with lightweight adapters across routing, scheduling, and graph problems; (ii) extreme-scale and cross-distribution generalization, exemplified by INViT~\citep{fang2024invit} with invariant nested views, scalable attention architectures reaching 100K-node VRPs~\citep{luo2025boosting}, and test-time projection learning (TTPL)~\citep{chen2025ttpl}; and (iii) constrained scheduling and representation interpretability, such as SLIM~\citep{corsini2024slim} for self-labeled JSSP learning without massive exact supervision, alongside recent probing analyses~\citep{zhang2025probing} examining how black-box NCO embeddings encode routing and scheduling constraints. Despite narrowing scale and cross-task gaps, NCO remains an instance-level black-box neural mapping requiring pre-training or test-time adaptation. In contrast, our work targets algorithm-level static program discovery, yielding compact, readable code with zero training or neural inference overhead at deployment.

\subsection{LLM-Driven Automated Heuristic Design}

LLMs have unlocked open-ended program search for heuristic design. Existing studies either prompt or fine-tune LLMs to output instance-specific solutions directly---which limits reuse and scalability---or embed LLMs as heuristic generators inside iterative search loops. FunSearch~\citep{romera2024funsearch} couples LLMs with island-based evolution to discover strong online bin packing and mathematical programs. EoH~\citep{liu2024eoh} co-evolves natural-language thoughts and executable code via exploration and modification operators, and EoH-S~\citep{liu2026eohs} extends this paradigm to complementary heuristic sets for heterogeneous distributions. ReEvo~\citep{ye2024reevo} introduces short- and long-term textual reflections as verbal gradients. MCTS-AHD~\citep{zheng2025mcts} replaces fixed elite populations with Monte Carlo Tree Search to nurture temporarily underperforming candidates. CALM~\citep{huang2026calm} co-evolves heuristics while updating a local LLM via reinforcement learning, and LACE~\citep{gong2026lace} formalizes a clean input--output--tool--heuristic interface with complementary evolution, achieving strong zero-shot generalization.

While these works advance search topologies, model fine-tuning, or qualitative reflection, their evaluation feedback remains confined to instance-level scalar scores, and most run fixed search budgets selecting final heuristics on the training set. Keeping LLM parameters frozen and building upon LACE's complementary evolutionary backbone, \cfahd{} operates along two orthogonal axes: upgrading feedback to causally verified local diagnostics and mitigating late-stage overfitting.

\subsection{Fine-Grained Process Guidance and Teacher-Assisted Search}

To overcome sparse terminal rewards, recent work explores fine-grained process signals for heuristic evolution. \citet{chen2026teacher} leverage pre-trained DRL solvers as behavioral teachers, querying neural action preferences on intermediate states visited by candidate programs. Although effective, training dedicated DRL teachers per task and performing frequent online neural rollouts incurs high upfront and runtime costs. Another related effort, Robusta~\citep{karimi2025robusta}, constructs adversarial failure instances to analyze performance gaps and patch a specific existing heuristic for robustness, rather than providing a general few-shot offline demonstration evolutionary framework. \cfahd{} pursues a lighter, domain-general route: using off-the-shelf solvers once offline on a handful of small instances, then applying millisecond-level counterfactual interventions to verify exact local objective gains without neural teachers or test-time solver calls.

\section{Methodology}

\subsection{Problem Formulation and Core Idea}

Consider a combinatorial optimization problem with instance space $\mathcal{I}$, feasible solution space $\mathcal{S}$, and minimization objective $J: \mathcal{S} \to \mathbb{R}$. A heuristic program defines a mapping $h: \mathcal{I} \to \mathcal{S}$. Standard AHD minimizes the mean normalized objective over a training set $\mathcal{D}_{\text{train}} \subset \mathcal{I}$:
\begin{equation}
    h^* = \arg\min_{h \in \mathcal{H}} F(h), \qquad F(h) = \frac{1}{|\mathcal{D}_{\text{train}}|} \sum_{x \in \mathcal{D}_{\text{train}}} \tilde{J}\big(h(x), x\big),
\end{equation}
where $\tilde{J}$ is a scale-normalized dimensionless score. In LLM-AHD, each candidate comprises a natural-language hypothesis paired with an executable Python program conforming to a uniform interface.

Returning only the scalar score $F(h)$ informs the LLM \emph{how well} a program performed, not \emph{why}. \cfahd{} embeds lightweight counterfactual diagnostics inside evolution: given high-quality offline reference solutions $s^*$ precomputed once on a small subset $\mathcal{D}_{\text{demo}} \subset \mathcal{D}_{\text{train}}$, for each parent heuristic $h$ we apply local counterfactual interventions wherever $h$'s decisions diverge from $s^*$ and measure the exact objective gain:
\begin{equation}
    \Delta = J\big(h(x)\big) - J\big(h_{\text{cf}}(x)\big),
\end{equation}
where $h_{\text{cf}}(x)$ denotes the counterfactual solution obtained by locally applying the reference choice while keeping the rest of $h$ unchanged. Only high-gain divergences satisfying $\Delta > 0$ enter the LLM prompt to guide cross-scale rule synthesis.

\subsection{An Illustrative Walkthrough}

\begin{figure}[t]
    \centering
    \includegraphics[width=\textwidth]{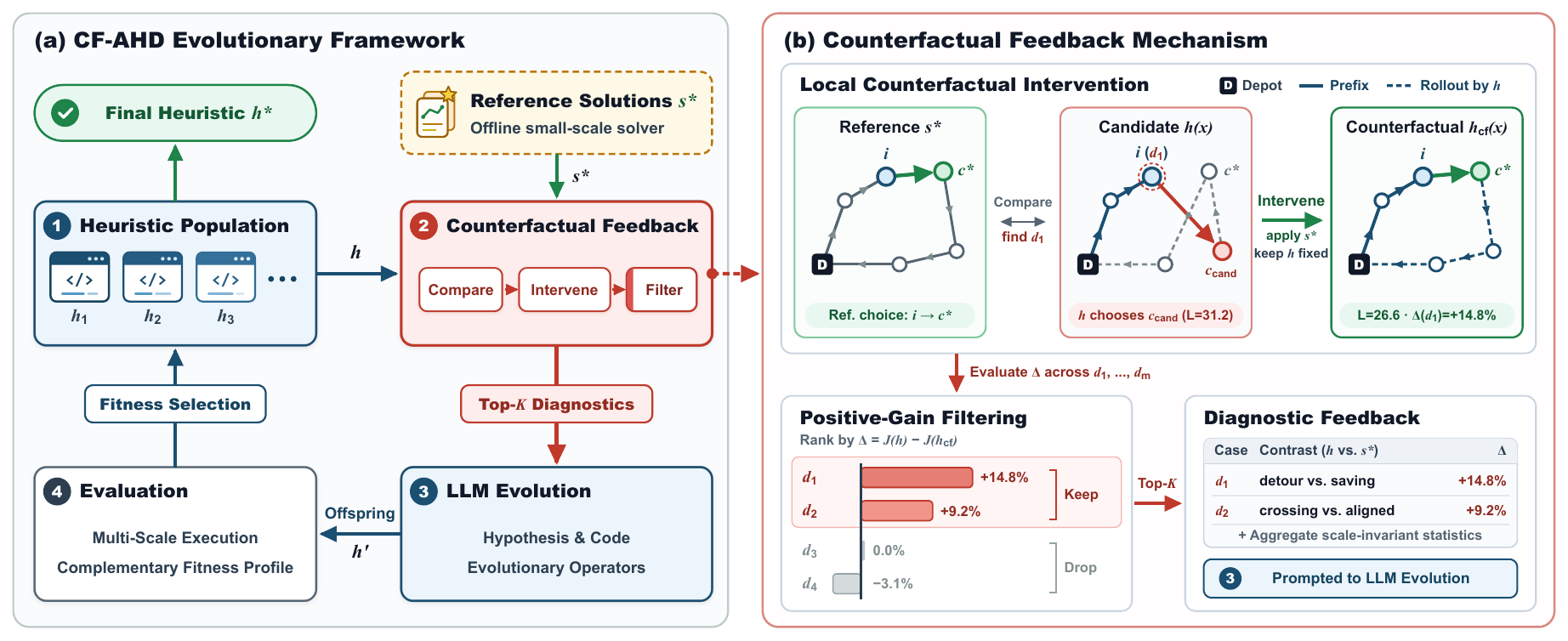}
    \caption{Overview of \cfahd{}. \textbf{(a)}~Evolutionary loop: offline references $s^*$ drive Counterfactual Feedback on parent $h$, passing top-$K$ diagnostics to LLM Evolution for offspring $h'$ under complementary fitness selection. \textbf{(b)}~Mechanism (closed route from depot $\mathbf{D}$): comparing $s^*$ and $h(x)$ isolates divergence $d_1$; locally applying $s^*$ with $h$ fixed yields gain $\Delta(d_1)$ for positive-gain filtering ($\Delta > 0$).}
    \label{fig:overview}
\end{figure}

Figure~\ref{fig:overview} illustrates the overall \cfahd{} evolutionary framework alongside an example of its counterfactual feedback mechanism; below, a concrete log entry from JSSP further details the contrast between scalar fitness and counterfactual feedback.

On a $10\times 10$ scheduling instance, a candidate heuristic yields a makespan of 898, compared to 834 from an offline CP-SAT reference solution. Scalar feedback delivers only the number 898, leaving the LLM blind to which machine or dispatching choice caused the delay across 100 operations.

Before querying the LLM, \cfahd{} compares the candidate and reference schedules machine by machine. On bottleneck machine 7 (relative load 0.864), the candidate schedules a long operation $v$ (processing time 76, remaining work 439) before a shorter operation $u$ (processing time 31, remaining work 393), whereas the reference reverses them. Holding all other machines' sequences fixed, the diagnoser advances $u$ ahead of $v$ and recomputes the schedule; the makespan immediately drops from 898 to 876 ($\Delta = +22$). Repeating this check across all 9 small demonstrations filters out neutral or harmful discrepancies and surfaces only the top-gain repairs alongside aggregate scale-invariant statistics (e.g., the fraction of high-gain repairs favoring shorter processing times or occurring on bottleneck machines).

From this verified causal evidence, the LLM directly hypothesizes that pure remaining-work dispatching lets long operations clog bottleneck machines and rewrites the priority scorer in a few lines to balance remaining work against current processing time---a scale-free rule that immediately transfers zero-shot to $100\times 20$ test instances.

\subsection{Counterfactual Evolutionary Loop on LACE}

\cfahd{} builds on LACE's single-objective complementary evolutionary backbone, maintaining a training elite portfolio of size 6 and generating offspring each round via five complementary operators: \emph{local refinement}, \emph{reflective restructuring}, \emph{complementary crossover}, \emph{strong--weak contrast}, and \emph{diversity injection}. Round 0 follows a decoupled three-step initialization (\emph{hypothesize $\to$ reflect $\to$ implement}): the LLM proposes structured hypotheses from counterfactual diagnostics of a classical baseline, prunes small-scale brittle ideas, and implements the surviving hypotheses into code.

From Round 1 onward, counterfactual diagnosis dynamically targets the \emph{current evolved parents} in each generation, forming a closed-loop residual-error reduction cycle (Algorithm~\ref{alg:cfahd}). Generated candidates pass syntax checks, AST deduplication, and fast pre-screening before full sandboxed training evaluation. For each parent, the top-$K$ ($K = 5\text{--}6$) positive-gain divergences are provided with the parent's source code and cross-scale profile; the LLM articulates a concise hypothesis before emitting executable code. Crucially, counterfactual divergences serve solely as diagnostic cues---never as an auxiliary training loss---and archive retention is strictly governed by the true physical objective.

\begin{algorithm}[t]
\caption{\cfahd{}: Counterfactual-Feedback Automated Heuristic Evolution}
\label{alg:cfahd}
\footnotesize
\renewcommand{\arraystretch}{1.18}
\vspace{2pt}
\noindent\textbf{Input:} Small offline demonstration set $\mathcal{D}_{\text{demo}}$, unlabeled large-scale probe set $\mathcal{D}_{\text{probe}}$, independent validation set $\mathcal{D}_{\text{val}}$, patience $P=3$, round cap $R_{\max}=20$.\\[2pt]
\noindent\textbf{Output:} Frozen static heuristic program $h^*$.
\vspace{3pt}
\hrule height 0.35pt
\vspace{3pt}
\noindent\begin{tabularx}{\textwidth}{@{}r@{\hspace{0.75em}}>{\raggedright\arraybackslash}X@{}}
\algnum{1}  & Run counterfactual diagnosis on the classical baseline; prompt the LLM via \emph{hypothesize $\to$ reflect $\to$ implement} to obtain initial population $\mathcal{H}_0$. \\
\algnum{2}  & Evaluate $\mathcal{H}_0$ on $\mathcal{D}_{\text{train}} = \mathcal{D}_{\text{demo}} \cup \mathcal{D}_{\text{probe}}$ and $\mathcal{D}_{\text{val}}$; initialize elite portfolio, validation champion $h^*$, and stagnation counter $s \gets 0$. \\
\algnum{3}  & \algkw{for} round $r = 1, 2, \dots, R_{\max}$ \algkw{do} \\
\algnum{4}  & \hangindent=1.2em\hspace{1.2em}Execute local counterfactual interventions on portfolio parents; retain top-$K$ divergences with $\Delta > 0$ and compact statistics. \\
\algnum{5}  & \hangindent=1.2em\hspace{1.2em}Generate offspring $\mathcal{H}_r$ via the five evolutionary operators using parent code, cross-scale profiles, and counterfactual summaries. \\
\algnum{6}  & \hangindent=1.2em\hspace{1.2em}Apply syntax validation, deduplication, and fast pre-screening to $\mathcal{H}_r$; evaluate surviving candidates on $\mathcal{D}_{\text{train}}$ and $\mathcal{D}_{\text{val}}$. \\
\algnum{7}  & \hangindent=1.2em\hspace{1.2em}Update the elite portfolio strictly by $\mathcal{D}_{\text{train}}$ scores; update validation champion $h^*$ by $\mathcal{D}_{\text{val}}$ scalar score. \\
\algnum{8}  & \hspace{1.2em}\algkw{if} $\mathcal{D}_{\text{val}}$ improvement $\ge \epsilon$ \algkw{then} $s \gets 0$ \algkw{else} $s \gets s + 1$. \\
\algnum{9}  & \hspace{1.2em}\algkw{if} $s \ge P$ \algkw{then break} \algcmt{Validation early stopping} \\
\algnum{10} & \algkw{return} frozen heuristic $h^*$. \\
\end{tabularx}
\vspace{2pt}
\end{algorithm}

\subsection{Instantiation Across Three Benchmark Domains}

Across JSSP, CVRP, and 1D OBP, all competing methods share identical feature extraction and solving frameworks, upon which \cfahd{} instantiates counterfactual interventions tailored to each decision structure (Table~\ref{tab:instantiation}). Full feature definitions, empirical interface usage across methods, and implementation details are provided in Appendices~\ref{app:interface}--\ref{app:details}.

\begin{itemize}\setlength{\itemsep}{3pt}
    \item \textbf{Feature extraction.} All three domains expose scale-invariant local and global state features---critical-path and machine-load features in JSSP, geometric and capacity-matching features in CVRP, and residual bin-capacity statistics in 1D OBP---enabling evolved rules to transfer across scales without hardcoded size parameters.
    \item \textbf{Solving framework.} CVRP and 1D OBP adopt a sequential constructive routing framework and an online bin-packing framework, respectively, where LLMs evolve only the embedded local scoring rule. Under JSSP's 2-second per-instance budget, purely constructive dispatching rules exhibit a clear performance ceiling; accordingly, the JSSP benchmark provides lightweight N5 critical-block neighborhood moves~\citep{nowicki1996fast} alongside dispatching construction, allowing all methods to orchestrate complete hybrid constructive-plus-refinement logic rather than artificially simplifying scheduling to pure dispatching.
    \item \textbf{Counterfactual intervention.} All tasks follow the same causal principle---holding the candidate rule fixed elsewhere, applying a demonstration divergence, and measuring the true objective gain $\Delta$---which naturally takes two forms: \emph{single-point replacement} and \emph{distributional calibration}. In \textbf{CVRP} and \textbf{JSSP}, single-point replacement is primary: CVRP forces the demonstration's next customer at a divergent step and completes the remaining routes deterministically with the candidate rule (measuring $\Delta L$); JSSP holds all other machines' orders fixed, advances a single misordered operation on one machine to match the reference order, and recomputes makespan ($\Delta C_{\max}$). When a JSSP schedule reaches a local optimum under local search where no single adjustment improves makespan, a short sequence of coordinated operation swaps toward the reference solution is applied to quantify the escape steps and temporary barrier. In \textbf{1D OBP}, because discrete integer bin counts prevent any single item move from changing total bins ($\Delta K \equiv 0$), the intervention uses residual-space priors extracted from offline demonstrations to apply a lightweight distributional bias to the candidate scoring rule over probe sequences, directly measuring integer bin savings $\Delta K$.
\end{itemize}

\begin{table}[t]
\centering
\caption{Instantiation of \cfahd{} across three heterogeneous combinatorial optimization benchmarks.}
\label{tab:instantiation}
\footnotesize
\setlength{\tabcolsep}{5pt}
\renewcommand{\arraystretch}{1.22}
\begin{tabularx}{\textwidth}{@{}l >{\raggedright\arraybackslash}p{2.9cm} >{\raggedright\arraybackslash}X >{\raggedright\arraybackslash}X r@{}}
\toprule
\textbf{Task} & \textbf{Offline Demos (One-Time)} & \textbf{Shared Solving Framework \& Features} & \textbf{Counterfactual Intervention} & \textbf{Diag.} \\
\midrule
\textbf{JSSP} & 9 CP-SAT (\texttt{245.0\,s}) & Dispatching + N5 moves + critical-path features & Single-machine op advance $\Delta C_{\max}$ (+ multi-step escape at local optima) & \texttt{0.80\,s} \\
\textbf{CVRP} & 9 HGS/OR-Tools (\texttt{180.1\,s} CPU) & Sequential constructive framework + geometric/capacity features & Single-step customer swap + candidate rollout ($\Delta L$) & \texttt{0.59\,s} \\
\textbf{1D OBP} & 6 Offline BFD (\texttt{0.036\,s}) & Online packing framework + residual-capacity features & Demo residual prior + local score calibration ($\Delta K$) & \texttt{0.75\,s} \\
\bottomrule
\end{tabularx}
\end{table}

\subsection{Cross-Scale Probes and Validation Early Stopping}

Evaluating fitness solely on small demonstrated instances risks evolving scale-specific tactics. \cfahd{} therefore augments each training set with a few \emph{unlabeled large-scale probe instances} (JSSP $30\times 20$/$50\times 20$/$100\times 20$; CVRP $N=200/300/400$; OBP $N=1000$). Probes require no solver calls: candidates are scored relative to a classical rule or theoretical lower bound, and training fitness averages normalized scores equally across size tiers.

To prevent late-stage overfitting and curtail wasted search budget, each task employs an independent, size-balanced validation set (20 JSSP, 24 CVRP, and 20 OBP instances). After each round, the validation champion is updated strictly by the scalar validation mean; evolution terminates early once $P=3$ consecutive rounds fail to improve the validation best by at least a noise threshold $\epsilon$, or upon reaching 20 rounds (dataset splits and $\epsilon$ values are detailed in Appendix~\ref{app:details}).

\section{Experiments}

\subsection{Experimental Setup}

\textbf{Benchmarks and evaluation protocol.} All training, validation, and test splits are verified strictly disjoint via SHA256 hashes. Every method is run across 3 independent seeds (42, 43, 44), reporting Mean $\pm$ Sample Std ($\text{ddof}=1$), with all final test evaluations executed serially on a single thread.
\begin{itemize}\setlength{\itemsep}{2pt}
    \item \textbf{JSSP}: 9 small demonstrations + 6 large probes for training, 20 validation instances, and 12 cross-scale OOD test instances ($30\times 20$, $50\times 20$, $100\times 20$, plus 3 classic Taillard benchmarks), 2.0\,s limit per instance, measured by mean Gap to reference makespan (\% $\downarrow$).
    \item \textbf{CVRP}: 9 small demonstrations + 6 large probes for training, 24 validation instances, tested on both 12 synthetic OOD instances ($N=100\text{--}500$) and \textbf{19 official real-world CVRPLib X benchmarks} ($N=101\text{--}1001$, Gap to best-known solution BKS \% $\downarrow$).
    \item \textbf{1D OBP}: 6 small Weibull demonstrations + 3 probes ($N=1000$) for training, 20 validation instances, tested on 15 three-dimensional OOD instances (scaling to $N=10{,}000$, $5\times$ capacity $C=500$, and unseen uniform OR-Style streams), measured by excess-bin Gap over the $L_1$ lower bound (\% $\downarrow$).
\end{itemize}

\textbf{Baselines and budget protocol.} We compare against classical domain rules (JSSP \texttt{FDD-MWKR} and \texttt{N5-Tabu}, CVRP \texttt{Nearest Neighbor}, OBP \texttt{Best-Fit}) and representative LLM-AHD methods: \textbf{EoH}~\citep{liu2024eoh}, \textbf{ReEvo}~\citep{ye2024reevo}, and demonstration-free standard \textbf{LACE}~\citep{gong2026lace} (identical evolutionary backbone without counterfactual feedback). All LLM methods share the same backbone LLM and unified task interfaces (usage statistics in Appendix~\ref{app:interface}), and offline prompt audits verify zero demonstration leakage (Appendix~\ref{app:details}). Following standard fixed-budget evaluation, \cfahd{} runs until validation early stopping ($N$ rounds), while all baselines without validation sets run to the rounded-up multiple of 5 rounds, $\lceil N/5 \rceil \times 5 \ge N$.

\subsection{Main Results and Cross-Scale Generalization}

Table~\ref{tab:main} summarizes out-of-distribution test performance across all four test suites. Using fewer average rounds (8.3--9.0), \cfahd{} consistently outperforms 10.0-round EoH, ReEvo, and demonstration-free LACE on every benchmark.

\begin{table}[t]
\centering
\caption{Main OOD test results across three benchmarks (3-seed Mean $\pm$ Sample Std, lower is better). \cfahd{} stops early on validation (8.3 / 8.3 / 9.0 rounds), while baselines run full rounded-up fixed budgets (10.0 rounds).}
\label{tab:main}
\footnotesize
\setlength{\tabcolsep}{6pt}
\renewcommand{\arraystretch}{1.20}
\begin{tabular}{@{}lcccc@{}}
\toprule
\textbf{Method} & \makecell{\textbf{JSSP}\\\textbf{(12 OOD, 2s)} $\downarrow$} & \makecell{\textbf{CVRPLib X}\\\textbf{(19 Real)} $\downarrow$} & \makecell{\textbf{CVRP}\\\textbf{(12 Syn.\ OOD)} $\downarrow$} & \makecell{\textbf{1D OBP}\\\textbf{(15 3D-OOD)} $\downarrow$} \\
\midrule
Classical Baseline & \makecell{13.56\% (\texttt{FDD})\\12.22\% (\texttt{Tabu})} & 26.45\% (\texttt{NN}) & 30.32\% (\texttt{NN}) & 4.39\% (\texttt{Best-Fit}) \\
EoH \textit{(10.0 rounds)} & 8.58 $\pm$ 1.63\% & 20.47 $\pm$ 2.90\% & 23.44 $\pm$ 4.74\% & 3.70 $\pm$ 0.10\% \\
ReEvo \textit{(10.0 rounds)} & 8.23 $\pm$ 1.94\% & 21.61 $\pm$ 3.75\% & 23.44 $\pm$ 3.82\% & 4.40 $\pm$ 0.02\% \\
LACE (No-Demo) \textit{(10.0 rounds)} & 6.32 $\pm$ 1.85\% & 22.26 $\pm$ 2.64\% & 21.46 $\pm$ 3.54\% & 4.30 $\pm$ 0.16\% \\
\midrule
\textbf{\cfahd{} (Ours)} \textit{(8.3 / 8.3 / 9.0)} & \textbf{4.84 $\pm$ 0.82\%} & \textbf{19.37 $\pm$ 1.61\%} & \textbf{18.01 $\pm$ 0.79\%} & \textbf{3.44 $\pm$ 0.28\%} \\
\bottomrule
\end{tabular}
\end{table}

\begin{itemize}\setlength{\itemsep}{2pt}
    \item \textbf{JSSP (strong large-scale extrapolation).} In 8.3 rounds on average, \cfahd{} achieves \textbf{4.84 $\pm$ 0.82\%}, improving over 10-round LACE (6.32\%) by 1.48 percentage points and over ReEvo (8.23\%) and EoH (8.58\%) by 3.39 and 3.74 points while halving cross-seed variance. Per tier, \cfahd{} attains 6.96\% ($30\times 20$), 1.62\% ($50\times 20$), 7.73\% (Taillard), and \textbf{$-2.75\%$} on $100\times 20$---surpassing the 60-second CP-SAT reference within 2.0\,s single-threaded runtime.
    \item \textbf{CVRP (robust real-world generalization).} On the 19 real-world \textbf{CVRPLib X} instances spanning 101--1001 customers, \cfahd{} reaches \textbf{19.37 $\pm$ 1.61\%}, outperforming all 10-round baselines by 1.10--2.89 points; on the 12 synthetic OOD instances it reaches \textbf{18.01 $\pm$ 0.79\%}, with less than one-quarter the standard deviation of competing LLM-AHD baselines.
    \item \textbf{1D OBP (three-dimensional OOD generalization).} Under $50\times$ item-count scaling ($N=10{,}000$), $5\times$ capacity shift ($C=500$), and unseen uniform OR-Style streams, 10-round LACE (4.30\%) and ReEvo (4.40\%) remain near \texttt{Best-Fit} (4.39\%), whereas \cfahd{} drops to \textbf{3.44 $\pm$ 0.28\%} in 9.0 rounds, surpassing EoH (3.70\%). Specifically, \cfahd{} achieves \textbf{3.07\%} on \texttt{Weibull 10k} (saving \textbf{33.2 bins} per instance over \texttt{Best-Fit}), 3.50\% on $C=500$ (16.9 bins saved), and 3.76\% on unseen \texttt{OR-Style} (5.6 bins saved).
\end{itemize}

\begin{figure}[t]
    \centering
    \includegraphics[width=\textwidth]{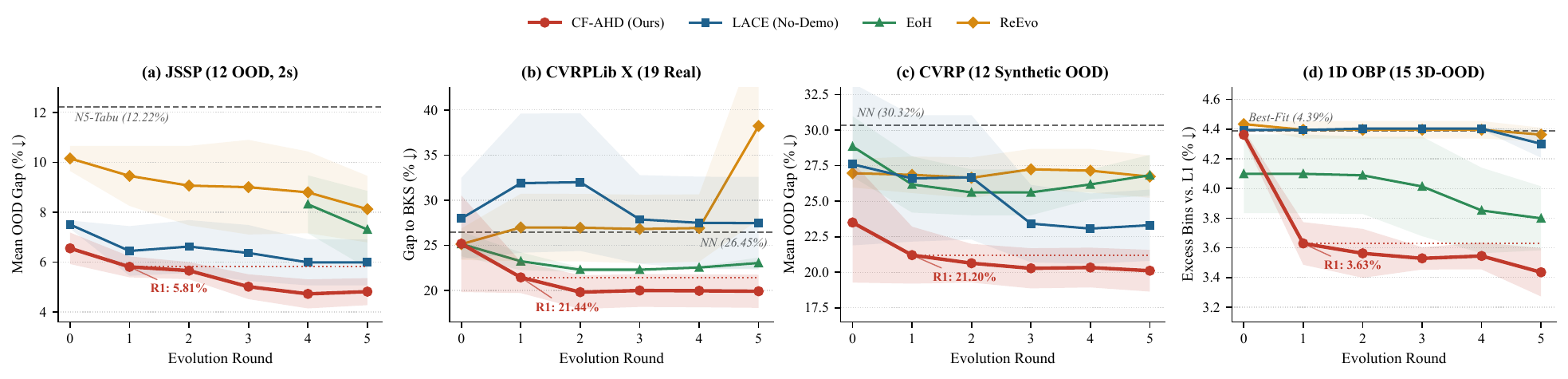}
    \caption{Round-by-round OOD sample-efficiency curves (3-seed mean $\pm$ standard error). On all four test suites, \cfahd{} at Round 1 (dotted crimson reference) already surpasses 5-round demonstration-free LACE, demonstrating $>2.5\times$ sample efficiency. Note: EoH on JSSP achieves 100\% OOD feasibility across all 3 seeds starting at Round 4.}
    \label{fig:sample_efficiency}
\end{figure}

\textbf{Sample efficiency.} As shown in Figure~\ref{fig:sample_efficiency}, across JSSP, CVRPLib X, synthetic CVRP, and 1D OBP, \cfahd{} at the end of Round 1 (5.81\% / 21.44\% / 21.20\% / 3.63\%) already surpasses 5-round demonstration-free LACE (5.99\% / 27.46\% / 23.31\% / 4.30\%), representing a \textbf{$>2.5\times$} gain in sample efficiency that widens over longer evolution.

\subsection{Ablation Studies}

Table~\ref{tab:ablation} evaluates four component ablations. Variants isolating counterfactual feedback share the same validation set and exact per-seed round count $N$ as \cfahd{}; removing validation runs the rounded-up fixed budget ($\lceil N/5 \rceil \times 5$ rounds).

\begin{table}[t]
\centering
\caption{Component ablation study across the three benchmarks (3-seed Mean $\pm$ Sample Std). Parenthetical JSSP score (5.08\%) denotes the matched-environment control re-run aligned to the same early-stop rounds $N$ as Q1--Q3.}
\label{tab:ablation}
\footnotesize
\setlength{\tabcolsep}{4.5pt}
\renewcommand{\arraystretch}{1.20}
\begin{tabular}{@{}llcccc@{}}
\toprule
\textbf{Ablation Dimension} & \textbf{Variant} & \textbf{Budget} & \makecell{\textbf{JSSP}\\\textbf{(12 OOD)} $\downarrow$} & \makecell{\textbf{CVRP}\\\textbf{(Syn / X)} $\downarrow$} & \makecell{\textbf{1D OBP}\\\textbf{(3D-OOD)} $\downarrow$} \\
\midrule
\textbf{Full Method} & \textbf{\cfahd{}} & \makecell{Early-stop\\(8.3/8.3/9.0)} & \makecell{\textbf{4.84 $\pm$ 0.82\%}\\\textit{(5.08\%)}} & \textbf{18.01\%} / \textbf{19.37\%} & \textbf{3.44 $\pm$ 0.28\%} \\
Q1: Ref.\ values only & \texttt{value\_only} & Aligned $N$ & 6.12 $\pm$ 1.49\% & --- & --- \\
Q2: Unverified diffs/stats & \texttt{unscored}/\texttt{stat\_only} & Aligned $N$ & 5.50 $\pm$ 0.72\% & 24.58\% / 23.54\% & 4.05 $\pm$ 0.64\% \\
Q3: Sign filter only & \texttt{positive\_uniform} & Aligned $N$ & 5.19 $\pm$ 0.69\% & --- & --- \\
Q4: w/o Val.\ early stop & \cfahd{} w/o Val & Fixed (10.0) & 5.11 $\pm$ 0.34\% & 17.74\% / 21.18\% & 3.44 $\pm$ 0.35\% \\
\bottomrule
\end{tabular}
\end{table}

\begin{itemize}\setlength{\itemsep}{2pt}
    \item \textbf{Reference objective values alone (Q1).} Supplying reference makespans (\texttt{value\_only}, 6.12\%) improves over no-demo LACE (6.32\%) by only 0.20 points and trails \cfahd{} (4.84\%, control 5.08\%) substantially: knowing the instance-level gap fails to localize decision errors.
    \item \textbf{Unverified raw divergences and statistics (Q2).} Keeping identical demonstrations while removing counterfactual verification causes consistent degradation across all tasks---JSSP rises to 5.50\%, CVRP synthetic and CVRPLib X degrade to 24.58\% and 23.54\% ($+6.57$ and $+4.17$ points), and OBP degrades to 4.05\%. Performance gains stem from causal counterfactual filtering rather than raw demonstration exposure.
    \item \textbf{Sign filtering vs.\ magnitude ranking (Q3).} Moving from raw divergences to full \cfahd{} combines two mechanisms: filtering out non-positive discrepancies ($\Delta \le 0$) and ranking positive repairs by $\Delta$ so the top-$K$ ($K=5\text{--}6$) prompt slots focus on highest-leverage bottlenecks. \texttt{positive\_uniform} retains binary sign filtering ($\Delta > 0$) while sampling uniformly from the positive pool. On JSSP, test Gap improves monotonically from raw divergences (5.50\%) to positive sign filtering (5.19\%) to magnitude-ranked top-$K$ selection (4.84\%, control 5.08\%; under the 5-round matched setting, 4.95\% $\to$ 4.58\%), indicating that sign filtering drives the largest leap while magnitude ranking adds a consistent further gain within the limited prompt budget.
    \item \textbf{Validation early stopping (Q4).} Removing validation consumes 10\%--17\% more rounds across all tasks while degrading JSSP to 5.11\% and widening OBP variance (0.35\% vs.\ 0.28\%). On CVRP \texttt{seed=42}, the training-best candidate \texttt{r008-02} scores 16.57\% on synthetic OOD but degrades to 24.80\% on real-world CVRPLib X (reaching 44.8\% on thousand-node \texttt{X-n1001-k43}); validation cleanly intercepts this overfit candidate and preserves \texttt{r006-04} (18.04\% on CVRPLib X), improving the 3-seed CVRPLib X mean by 1.81 points and halving standard deviation.
\end{itemize}

\subsection{Efficiency and Computational Cost}

Table~\ref{tab:efficiency} summarizes evolutionary rounds, LLM API queries, token usage, and test-time inference latency (full single-process stage-wise runtime breakdowns appear in Appendix~\ref{app:cost}, Table~\ref{tab:cost_full}).

\begin{table}[t]
\centering
\caption{Efficiency comparison across tasks (3-seed means; order: \textbf{\cfahd{}} / LACE / EoH / ReEvo). One-time offline demonstration solving (JSSP 245.0\,s, CVRP 180.1\,s, OBP 0.036\,s) is amortized across all runs.}
\label{tab:efficiency}
\footnotesize
\setlength{\tabcolsep}{7pt}
\renewcommand{\arraystretch}{1.20}
\begin{tabular}{@{}lcccc@{}}
\toprule
\textbf{Task} & \textbf{Mean Rounds} & \textbf{LLM Calls} & \textbf{Total Tokens (k)} & \textbf{Test Latency / Inst.} \\
\midrule
\textbf{JSSP} & \textbf{8.3} / 10.0 / 10.0 / 10.0 & \textbf{39.0} / 47.3 / 49.0 / 75.3 & 637.0 / 635.7 / 458.1 / 729.9 & \texttt{1.92\,s} \\
\textbf{CVRP} & \textbf{8.3} / 10.0 / 10.0 / 10.0 & \textbf{35.7} / 42.3 / 42.3 / 70.3 & 259.7 / 188.6 / 104.9 / 223.0 & \texttt{188.9\,ms} \\
\textbf{1D OBP} & \textbf{9.0} / 10.0 / 10.0 / 10.0 & \textbf{39.0} / 43.3 / 42.7 / 69.3 & 242.3 / 117.8 / 111.3 / 200.3 & \texttt{219.8\,ms} \\
\bottomrule
\end{tabular}
\end{table}

Three efficiency properties stand out: (i) \emph{counterfactual diagnosis is nearly free}, requiring 0.59--0.80\,s per candidate ($<6\%$ of total training time), while one-time offline demonstrations are reused across all seeds; (ii) \emph{LLM query count is lowest across all tasks} (35.7--39.0 calls, 45\%--49\% fewer than ReEvo), and combined LLM + training evaluation time on JSSP and CVRP is even lower than demonstration-free LACE; and (iii) additional wall-clock overhead lies strictly in embarrassingly parallel read-only validation evaluations, taking 2--12 minutes on a standard 4--8 core CPU. At test time, frozen heuristics execute standalone without solvers or LLMs, requiring $\sim 0.2$\,s per CVRP or OBP instance.

\subsection{Mechanistic Validation and Interpretability}

\begin{figure}[t]
    \centering
    \includegraphics[width=\textwidth]{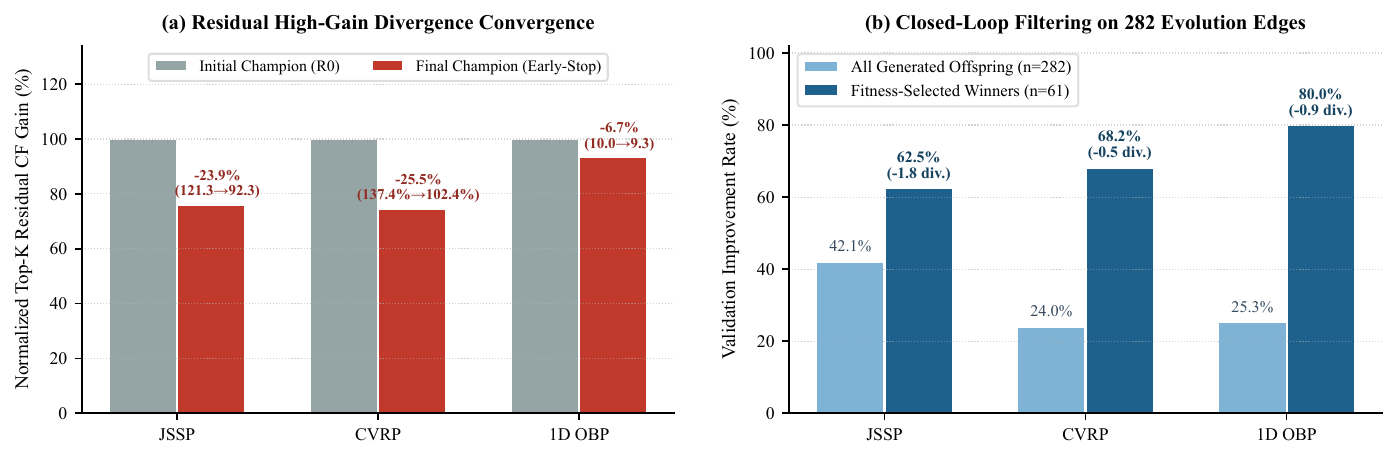}
    \caption{Mechanistic validation of \cfahd{}. (a) Normalized top-$K$ residual counterfactual gain drops substantially from the initial R0 champion to the final early-stopped champion across all tasks (3-seed mean). (b) Across 282 parent$\to$child evolution edges, fitness selection filters out downstream ripple effects so that winning offspring reduce net divergences and simultaneously improve validation performance in 62.5\%--80.0\% of steps.}
    \label{fig:mechanistic}
\end{figure}

We analyze counterfactual divergence trajectories aggregated across seeds alongside the structure of evolved static heuristics (Figure~\ref{fig:mechanistic} and Table~\ref{tab:edges}).

\textbf{Convergence of residual high-gain divergences.} From the Round-0 champion to the final early-stopped champion (3-seed mean), residual positive divergences and their top-3 cumulative gains decline steadily: on JSSP, count drops from 13.0 to 12.0 and top-3 makespan gain shrinks from 121.3 to 92.3 (\textbf{$-23.9\%$}); on CVRP, count drops from 81.0 to 69.3 ($-14.4\%$) and top-3 distance gain compresses from 137.4\% to 102.4\% (\textbf{$-25.5\%$}); on OBP, positive intervention count and total bin savings drop by 5.6\% and 6.7\%. All tasks stabilize at a non-zero plateau, confirming that evolved rules capture generalizable patterns rather than memorizing instance-specific demonstration quirks.

\textbf{Directed parent$\to$child elimination and closed-loop filtering.} Aggregating all \textbf{282 parent-to-child evolution edges} across the 9 runs (Table~\ref{tab:edges}) highlights the complementary roles of counterfactual prompting and true-objective selection. Raw LLM-generated offspring directly eliminate \textbf{50.6\%--75.5\%} of targeted parent divergences, demonstrating accurate causal comprehension. Because single-point edits in tightly coupled optimization can occasionally induce downstream side effects, fitness selection filters out noisy ripples: across all three tasks, winning offspring achieve a \textbf{negative net divergence change} ($-1.8$, $-0.5$, $-0.9$) while simultaneously improving independent validation performance in \textbf{62.5\%--80.0\%} of transitions.

\begin{table}[t]
\centering
\caption{Aggregate statistics over 282 parent$\to$child evolution edges (All Generated Offspring / \textbf{Fitness-Selected Winners}).}
\label{tab:edges}
\footnotesize
\setlength{\tabcolsep}{8pt}
\renewcommand{\arraystretch}{1.20}
\begin{tabular}{@{}llccc@{}}
\toprule
\textbf{Task} & \textbf{Edge Subset ($n$)} & \textbf{Target Elim.\ Rate} & \textbf{Net Div.\ Change} & \textbf{Val.\ Impr.\ Rate} \\
\midrule
\textbf{JSSP} & All (95) / \textbf{Winners (24)} & 50.6\% / \textbf{51.2\%} & $+0.7$ / \textbf{$-1.8$} & 42.1\% / \textbf{62.5\%} \\
\textbf{CVRP} & All (96) / \textbf{Winners (22)} & 75.5\% / \textbf{60.6\%} & $+12.6$ / \textbf{$-0.5$} & 24.0\% / \textbf{68.2\%} \\
\textbf{1D OBP} & All (91) / \textbf{Winners (15)} & 55.4\% / \textbf{60.3\%} & $+0.6$ / \textbf{$-0.9$} & 25.3\% / \textbf{80.0\%} \\
\bottomrule
\end{tabular}
\end{table}

\textbf{Interpretability of evolved heuristics.} Inspecting the frozen programs reveals concise, physically meaningful logic:
\begin{itemize}\setlength{\itemsep}{2pt}
    \item On \textbf{1D OBP} (\texttt{seed=44} champion), $\sim 30$ lines of dimensionless scoring establish three clear potential fields: a sharp reward for near-exact fills (residual capacity $\to 0$), a broad primary attraction around high-reuse complementary residuals ($\approx 0.30$) smoothly modulated by open-bin fill ratio and bucket scarcity, and a negative penalty valley over dead-zone fragments in $(0.05, 0.20)$ that are hard to fill later. Without retraining, this rule transfers zero-shot to $5\times$ capacity and 10K-item streams at 3.16\% excess bins.
    \item On \textbf{CVRP} (\texttt{seed=42} champion), the rule cleanly decouples route seeding from extension: new routes seed at distant, spatially sparse, low-demand customers to prevent early fragmentation, while route extension balances Clarke--Wright savings, step distance, angular sector progress, and end-of-route capacity fit, dynamically adapting weights with the remaining unvisited ratio to achieve 18.04\% Gap on real-world CVRPLib X.
\end{itemize}

\section{Conclusion and Limitations}

We presented \cfahd{}, a counterfactual-feedback framework for LLM-driven automated heuristic design under few-shot low-cost offline demonstrations. By executing lightweight local counterfactual interventions prior to code generation to surface causally verified high-gain divergences---paired with unified instantiations across heterogeneous solving frameworks and validation-based early stopping---\cfahd{} advances feedback from coarse instance-level scalars to decision-level causal diagnostics. Extensive evaluations on JSSP, CVRP (including CVRPLib X), and 3D-OOD 1D OBP confirm consistent improvements over EoH, ReEvo, and LACE with fewer LLM calls and over $2.5\times$ sample efficiency.

Two limitations merit future investigation. First, offline demonstration generation assumes access to a solver capable of producing quality reference solutions on very small instances; bootstrapping counterfactual proposals for purely black-box simulation problems lacking small-scale solvers remains open. Second, our interventions currently focus on single-step replacements, short-horizon escapes, or one-dimensional distributional calibrations; integrating counterfactual feedback with tree-based search or RL model adaptation (e.g., MCTS-AHD and CALM) and multi-stage joint interventions is a promising direction for deeply coupled optimization domains.

\bibliographystyle{plainnat}
\bibliography{references}

\clearpage
\appendix
\sloppy

\section{Shared Interface Specifications and Empirical Usage Statistics}
\label{app:interface}

This appendix lists the complete primitives and dimensionless features shared by all competing methods, together with static source-code usage statistics computed over every evaluated candidate and final champion across all 3 seeds (42, 43, 44) corresponding to Table~\ref{tab:main}.

\subsection{Interface Primitives and Feature Lists}

\begin{itemize}\setlength{\itemsep}{2pt}
    \item \textbf{JSSP (7 pure-Python primitives)}: feature extraction and verification (\texttt{schedule\_features}, \texttt{evaluate\_output}); dispatching construction and disjunctive-graph decoding (\texttt{dispatch\_schedule}, \texttt{dispatch\_with\_scorer}, \texttt{schedule\_from\_machine\_orders}); and N5 critical-block neighborhood moves (\texttt{n5\_moves}, \texttt{try\_move}).
    \item \textbf{CVRP (\texttt{stepwise\_construct} + 16 dimensionless features/states)}: 10 candidate features (\texttt{dist\_curr\_nn1}, \texttt{dist\_curr\_d0}, \texttt{dist\_depot\_norm}, \texttt{saving\_norm}, \texttt{ang\_sector\_norm}, \texttt{demand\_ratio}, \texttt{rem\_cap\_after}, \texttt{fit\_ratio}, \texttt{nn1\_norm}, \texttt{is\_seed}) and 6 state variables (\texttt{at\_depot}, \texttt{rem\_cap\_ratio}, \texttt{route\_len}, \texttt{unvisited\_ratio}, \texttt{curr\_depot\_norm}, \texttt{n\_routes\_done}).
    \item \textbf{1D OBP (\texttt{stepwise\_construct} + 12 dimensionless features/states)}: 7 bucket features (\texttt{rem\_norm}, \texttt{after\_rem\_norm}, \texttt{fit\_ratio}, \texttt{is\_exact\_fit}, \texttt{fill\_after}, \texttt{bin\_count\_frac}, \texttt{rem\_rank\_norm}) and 5 global states (\texttt{item\_norm}, \texttt{n\_open\_bins}, \texttt{n\_unique\_rems}, \texttt{avg\_open\_fill}, \texttt{mean\_feas\_rem}).
\end{itemize}

\subsection{Empirical Invocation Statistics Across Competing Methods}

\begin{table}[H]
\centering
\caption{JSSP primitive usage rates across all evaluated candidates (3 seeds, Table~\ref{tab:main} runs). Mean distinct primitives used per candidate out of 7 and per-primitive adoption percentage (with mean references/candidate for \texttt{evaluate\_output}).}
\label{tab:jssp_tools}
\scriptsize
\setlength{\tabcolsep}{3.6pt}
\renewcommand{\arraystretch}{1.20}
\begin{tabular}{@{}lcccccccc@{}}
\toprule
\textbf{Method (Cands)} & \makecell{\textbf{Avg.}\\\textbf{Prim.}} & \makecell{\texttt{dispatch}\\\texttt{\_sched}} & \makecell{\texttt{dispatch}\\\texttt{\_scorer}} & \makecell{\texttt{n5}\\\texttt{\_moves}} & \makecell{\texttt{try}\\\texttt{\_move}} & \makecell{\texttt{sched}\\\texttt{\_feat}} & \makecell{\texttt{from}\\\texttt{\_orders}} & \makecell{\texttt{eval\_output}\\\textbf{(refs)}} \\
\midrule
\textbf{\cfahd{}} (106) & 6.13 / 7 & 100.0\% & 100.0\% & 100.0\% & 100.0\% & 86.8\% & 30.2\% & 96.2\% (1.24) \\
LACE No-Demo (123) & \textbf{6.14 / 7} & 100.0\% & 100.0\% & 99.2\% & 100.0\% & 82.1\% & 41.5\% & 91.1\% (1.03) \\
EoH (116) & 5.74 / 7 & 100.0\% & 94.8\% & 34.5\% & 92.2\% & 83.6\% & \textbf{69.0\%} & \textbf{100.0\%} (2.57) \\
ReEvo (124) & 5.10 / 7 & 100.0\% & 100.0\% & 98.4\% & 100.0\% & 7.3\% & 4.8\% & \textbf{100.0\%} (4.19) \\
\bottomrule
\end{tabular}
\end{table}

As shown in Table~\ref{tab:jssp_tools}, demonstration-free LACE utilizes slightly more distinct JSSP primitives per candidate (6.14/7) than \cfahd{} (6.13/7), while EoH and ReEvo invoke \texttt{schedule\_from\_machine\_orders} and \texttt{evaluate\_output} more frequently. Likewise, Table~\ref{tab:stepwise_feats} shows 100\% framework adoption on CVRP and OBP; notably, \cfahd{} uses \emph{fewer} CVRP features (9.45/16) than LACE (11.85/16) and ReEvo (12.54/16), avoiding scale-sensitive states such as \texttt{route\_len} (3\% vs.\ 72\% in LACE).

\begin{table}[H]
\centering
\caption{CVRP and 1D OBP solving-framework adoption and dimensionless feature utilization across 3 seeds.}
\label{tab:stepwise_feats}
\footnotesize
\setlength{\tabcolsep}{4pt}
\renewcommand{\arraystretch}{1.22}
\begin{tabularx}{\textwidth}{@{}llccc>{\raggedright\arraybackslash}X@{}}
\toprule
\textbf{Task} & \textbf{Method (Cands)} & \makecell{\textbf{Frmw.}\\\textbf{Use}} & \makecell{\textbf{Feats}\\\textbf{(All)}} & \makecell{\textbf{Feats}\\\textbf{(Champs)}} & \textbf{Key Feature Usage Contrast} \\
\midrule
\multirow{4}{*}{\makecell[l]{\textbf{CVRP}\\(16)}} & \textbf{\cfahd{}} (110) & 100\% & \textbf{9.45} & 9.33 & Focuses on \texttt{saving\_norm} (100\%), \texttt{ang\_sector\_norm} (96\%); avoids \texttt{route\_len} (3\%) \\
 & LACE No-Demo (124) & 100\% & 11.85 & 11.00 & Heavy scale-sensitive states (\texttt{route\_len} 72\%, \texttt{n\_routes\_done} 29\%) \\
 & EoH (124) & 100\% & 9.06 & 9.00 & Low adoption of angular sector feature (\texttt{ang\_sector\_norm} 38\%) \\
 & ReEvo (126) & 100\% & 12.54 & 11.67 & Nearly all features combined (\texttt{route\_len} 51\%, \texttt{n\_routes\_done} 39\%) \\
\midrule
\multirow{4}{*}{\makecell[l]{\textbf{1D OBP}\\(12)}} & \textbf{\cfahd{}} (111) & 100\% & 8.40 & 7.33 & Consistently uses \texttt{bin\_count\_frac} (96\%) and \texttt{rem\_rank\_norm} (97\%) \\
 & LACE No-Demo (120) & 100\% & 7.05 & 6.00 & Full core use (\texttt{rem\_norm} 96\%, \texttt{is\_exact\_fit} 98\%); \texttt{bin\_count\_frac} 45\% \\
 & EoH (123) & 100\% & 7.46 & 6.67 & Balanced feature use (\texttt{bin\_count\_frac} 61\%, \texttt{rem\_rank\_norm} 77\%) \\
 & ReEvo (123) & 100\% & 7.71 & 7.33 & Matches \cfahd{} champion count (\texttt{bin\_count\_frac} 75\%, \texttt{rem\_rank\_norm} 78\%) \\
\bottomrule
\end{tabularx}
\end{table}

\section{Experimental Configuration and Counterfactual Implementation Details}
\label{app:details}

\subsection{Dataset Splits and Early-Stopping Thresholds}

\begin{itemize}\setlength{\itemsep}{2pt}
    \item \textbf{JSSP}: 9 small demonstrations ($10\times 10$, $15\times 15$, $20\times 15$, 3 each) + 6 unlabeled probes ($30\times 20$, $50\times 20$, $100\times 20$, 2 each); 20 validation instances (4 each across five tiers from $15\times 15$ to $100\times 20$), $\epsilon = 0.002$; 12 OOD test instances ($30\times 20$, $50\times 20$, $100\times 20$, 3 each + 3 Taillard benchmarks).
    \item \textbf{CVRP}: 9 small demonstrations ($N=50/75/100$, 3 each) + 6 unlabeled probes ($N=200/300/400$, 2 each); 24 validation instances (4 each across six tiers $N=50\text{--}400$), $\epsilon = 0.05$ percentage points; 12 synthetic OOD ($N=100/200/300/500$, 3 each) + 19 official CVRPLib X instances (\texttt{X-n101-k25} through \texttt{X-n1001-k43}).
    \item \textbf{1D OBP}: 6 small Weibull demonstrations ($N=200/300$, 3 each, $C=100$) + 3 unlabeled probes ($N=1000$); 20 validation instances ($N=500/1000$, 10 each), $\epsilon = 0.02$ percentage points; 15 3D-OOD test instances (\texttt{Weibull 1k/5k/10k} at $C=100$, \texttt{Weibull 5k} at $C=500$, and uniform \texttt{OR-Style} $U(20,100)$ at $C=150$, 3 each).
\end{itemize}

\subsection{Offline Prompt Leakage Audit}

Prior to experimentation, 188 static regex and field-level checks were run across initialization, reflection, and evolutionary prompts for all demonstration-free baselines (\texttt{no\_demo}, EoH, ReEvo) and ablation variants, verifying zero leakage of reference objectives, counterfactual field names, or positive-gain statistics (0 forbidden matches).

\subsection{Counterfactual Intervention Algorithms and Trigger Rates}

\begin{itemize}\setlength{\itemsep}{2pt}
    \item \textbf{JSSP two-level diagnosis.} In the construction layer, for every critical-operation inversion between the candidate and reference schedule on a machine, the diagnoser advances the reference-preferred operation ahead of the conflicting operation while keeping all other machines' orders unchanged, rejects precedence cycles, and recomputes earliest start times to measure $\Delta C_{\max} > 0$ (100\% valid trigger rate across all generations). In the local-search layer, when a post-N5 schedule stalls at a local optimum, guided critical-path relinking executes up to 12 minimal-makespan feasible insertions toward the reference schedule, recording escape steps, machines touched, and peak barrier height (untriggered on $\sim 31.5\%$ of parents).
    \item \textbf{CVRP single-step rollout.} Using non-depot customer adjacencies from offline reference routes, up to 24 evenly spaced route-extension divergences (\texttt{curr > 0}) are selected per demonstration; at each divergence, the reference neighbor is forced and the candidate's unchanged scorer completes the remaining tour deterministically to obtain $\Delta L > 0$ (100\% valid trigger rate).
    \item \textbf{1D OBP distributional prior and score calibration.} From the 6 small offline BFD demonstrations, 20-bin normalized terminal waste histograms and fillable-residual density curves are fitted. Over $N=1000$ training probes, three targeted local biases (penalizing excess waste zones, steering toward fillable zones, and encouraging complement matching) are added to the candidate's normalized scores and deterministically re-evaluated to retain verified integer bin savings $\Delta K > 0$ and dimensionless feature shifts.
\end{itemize}

\section{Complete Single-Process Runtime and Token Accounting}
\label{app:cost}

Table~\ref{tab:cost_full} converts multi-process logs into single-process equivalent wall-clock times and reports complete token usage across all methods and tasks (3-seed means).

\begin{table}[H]
\centering
\caption{Complete single-process equivalent runtime (seconds) and token breakdown (3-seed means). Excludes reusable one-time offline demonstrations (JSSP 245.0\,s, CVRP 180.1\,s, OBP 0.036\,s).}
\label{tab:cost_full}
\scriptsize
\setlength{\tabcolsep}{4pt}
\renewcommand{\arraystretch}{1.20}
\begin{tabular}{@{}llcccccccc@{}}
\toprule
\textbf{Task} & \textbf{Method} & \textbf{Rnds} & \makecell{\textbf{LLM}\\\textbf{Calls}} & \makecell{\textbf{LLM}\\\textbf{(s)}} & \makecell{\textbf{Train}\\\textbf{Eval (s)}} & \makecell{\textbf{Val}\\\textbf{Eval (s)}} & \makecell{\textbf{Total}\\\textbf{(s)}} & \makecell{\textbf{Tokens}\\\textbf{(k)}} & \makecell{\textbf{Test}\\\textbf{/ Inst.}} \\
\midrule
\multirow{4}{*}{\textbf{JSSP}} & \textbf{\cfahd{}} & \textbf{8.3} & \textbf{39.0} & 601.8 & 1030.6 & 1346.8 & 2979.2 & 637.0 & \texttt{1.92\,s} \\
 & LACE (No-Demo) & 10.0 & 47.3 & 612.2 & 1147.6 & 0.0 & 1759.9 & 635.7 & \texttt{1.92\,s} \\
 & EoH & 10.0 & 49.0 & 624.0 & 965.7 & 0.0 & 1589.7 & 458.1 & \texttt{1.92\,s} \\
 & ReEvo & 10.0 & 75.3 & 738.0 & 1181.5 & 0.0 & 1919.4 & 729.9 & \texttt{1.92\,s} \\
\midrule
\multirow{4}{*}{\textbf{CVRP}} & \textbf{\cfahd{}} & \textbf{8.3} & \textbf{35.7} & 157.6 & 103.5 & 192.2 & 453.3 & 259.7 & \texttt{188.9\,ms} \\
 & LACE (No-Demo) & 10.0 & 42.3 & 199.2 & 120.2 & 0.0 & 319.4 & 188.6 & \texttt{188.9\,ms} \\
 & EoH & 10.0 & 42.3 & 171.7 & 123.7 & 0.0 & 295.4 & 104.9 & \texttt{188.9\,ms} \\
 & ReEvo & 10.0 & 70.3 & 286.0 & 124.5 & 0.0 & 410.6 & 223.0 & \texttt{188.9\,ms} \\
\midrule
\multirow{4}{*}{\textbf{1D OBP}} & \textbf{\cfahd{}} & \textbf{9.0} & \textbf{39.0} & 194.6 & 81.0 & 169.7 & 445.3 & 242.3 & \texttt{219.8\,ms} \\
 & LACE (No-Demo) & 10.0 & 43.3 & 148.4 & 77.0 & 0.0 & 225.4 & 117.8 & \texttt{219.8\,ms} \\
 & EoH & 10.0 & 42.7 & 173.6 & 75.5 & 0.0 & 249.1 & 111.3 & \texttt{219.8\,ms} \\
 & ReEvo & 10.0 & 69.3 & 273.0 & 77.1 & 0.0 & 350.1 & 200.3 & \texttt{219.8\,ms} \\
\bottomrule
\end{tabular}
\end{table}

\end{document}